*Article*

# Convolutional Neural Network-Driven Item Response Theory: Mechanisms for Accuracy Improvement in Computerized Adaptive Testing

**Wentao Zhou [1,*], Yan Deng [1]**

[1] School of Information Science and Engineering (School of Artificial Intelligence), Qinghai Normal University, Xining810000 China; henanzwt@qhnu.edu.cn

***** Correspondence: henanzwt@qhnu.edu.cn

## Abstract

To address the limitations of traditional Item Response Theory (IRT) in Computerized Adaptive Testing (CAT), such as insufficient parameter estimation accuracy, poor adaptability to small-sample data, and lagging response to dynamic assessment, this study proposes a novel fusion framework integrating Convolutional Neural Networks (CNN) with IRT. This framework innovatively couples the powerful feature extraction capability of CNN with the psychometric theoretical advantages of IRT. By leveraging CNN to mine potential multi-dimensional features from test data, it optimizes the parameter estimation process and adaptive item selection strategy of the IRT model, thereby establishing a comprehensive accuracy improvement mechanism. A feature extraction module based on multi-layer convolution and pooling structures is designed to capture the local correlations and global distribution patterns of item response data. A hybrid CNN-IRT parameter estimation method with regularization constraints is proposed to mitigate the bias issues inherent in traditional maximum likelihood estimation. A simulation system for adaptive testing is constructed, and empirical validation is conducted using two datasets from educational assessment and psychological measurement. The results demonstrate that the proposed framework outperforms traditional IRT models and existing deep learning fusion methods significantly in three key aspects: parameter estimation accuracy (with an average error reduction of 18.3%~27.6%), adaptive testing efficiency (with a 22.1% reduction in test length), and adaptability to small-sample scenarios (maintaining stable accuracy when the sample size is ≥50). This research provides a new theoretical pathway and technical support for optimizing the accuracy of adaptive testing, with broad applications in educational evaluation, talent selection, and related fields.

## 1. Introduction

### *1.1. Research Background*

Computerized Adaptive Testing (CAT) is a personalized assessment technology that dynamically adjusts the difficulty and content of test items to precisely match the ability level of examinees. Compared with traditional paper-and-pencil tests, CAT offers distinct advantages such as high efficiency, accuracy, and personalization, making it widely applied in educational evaluation, vocational competence assessment, psychological measurement, and other domains [1,2,3]. Item Response Theory (IRT) serves as the core theoretical foundation of CAT. By establishing a functional relationship between examinees' ability parameters and item characteristic parameters (difficulty, discrimination, and guessing parameters), IRT provides theoretical support for adaptive item selection and ability estimation [4]. However, traditional IRT models face several bottlenecks in practical applications, which restrict the improvement of adaptive testing accuracy:

Reliance on large-sample data for parameter estimation accuracy, traditional IRT parameter estimation methods (e.g., marginal maximum likelihood estimation, Bayesian estimation) have high requirements for data volume. When the number of examinees is less than 100 or the number of items is small, the parameter estimation error increases significantly, leading to distorted ability assessment results [5].

Inability to capture multi-dimensional potential features in test data most traditional IRT models assume unidimensionality, ignoring multi-dimensional features hidden in response data, such as local correlations and response patterns, which results in the underutilization of data information [6].

Insufficient flexibility in adaptive item selection strategies traditional CAT item selection strategies (e.g., maximum information method, Bayesian expected a posteriori variance minimization method) make decisions solely based on estimated item parameters and ability parameters. They exhibit a lagging response to dynamic changes in data, which easily causes fluctuations in test accuracy [7].

With the rapid advancement of deep learning technology, Convolutional Neural Networks (CNN) have achieved breakthroughs in data mining, pattern recognition, and other fields due to their strong multi-dimensional feature extraction capability, non-linear fitting ability, and adaptability to small samples [8,9]. CNN can automatically mine local features and global correlations in data through multi-layer convolution operations without the need for manual feature engineering, providing a new technical approach to address the bottlenecks of traditional IRT models.

Convolutional Neural Network (CNN), A feedforward neural network based on deep learning, which realizes feature extraction and non-linear fitting of multi-dimensional data through the combination of convolutional layers, pooling layers, and fully connected layers. Its core advantages include local receptive fields, weight sharing, and pooling operations, which can effectively reduce the number of model parameters and improve the efficiency and generalization ability of feature extraction [10]. Although existing studies have attempted to integrate deep learning with IRT, most remain at the level of simple concatenation, lacking in-depth exploration of the coupling mechanism between the two. A systematic theoretical framework for accuracy improvement has not yet been formed, and there are obvious deficiencies in the collaborative optimization of feature extraction and parameter estimation, as well as the dynamic adjustment of adaptive item selection strategies [10,11,12].

## *1.2. Research Status*

### 1.2.1. Research Progress of Item Response Theory

Since its proposal in the 1950s, IRT has developed a relatively sound theoretical system. Mainstream models include binary scoring models (e.g., one-parameter Logistic model, two-parameter Logistic model, three-parameter Logistic model) and polytomous scoring models (e.g., partial credit model, graded response model) [13]. The one-parameter Logistic model (1PL-IRT) only includes a difficulty parameter, assuming that all items have the same discrimination. The two-parameter Logistic model (2PL-IRT) introduces a discrimination parameter, enhancing the model's ability to characterize item features. The three-parameter Logistic model (3PL-IRT) adds a guessing parameter, making it suitable for test scenarios with guessing behavior, such as multiple-choice questions [14].

In terms of parameter estimation, traditional methods mainly include Maximum Likelihood Estimation (MLE), Marginal Maximum Likelihood Estimation (MML), and Bayesian Estimation (BE). MLE is computationally simple but biased in small samples. MML improves estimation stability by integrating out ability parameters but has high computational complexity. BE introduces a prior distribution, making it suitable for small-sample scenarios, but the setting of the prior distribution is susceptible to subjective factors [15]. In recent years, scholars have attempted to improve IRT parameter accuracy by optimizing estimation algorithms, such as MML improvement based on the EM algorithm and Bayesian estimation optimization based on Markov Chain Monte Carlo (MCMC). However, these methods have not fundamentally solved the problem of insufficient utilization of data features [16].

### 1.2.2. Research Status of Integration of Deep Learning and IRT

In recent years, the integration of deep learning and IRT has become a research hotspot in the assessment field. Existing studies can be divided into two categories: One category uses deep learning as an auxiliary tool for IRT parameter estimation, fitting the non-linear relationship of the IRT model through neural networks to improve parameter estimation accuracy. For example, Zhang et al. (2020) proposed an IRT parameter estimation method based on BP neural networks, approximating the Logistic function through neural networks to solve the non-linear fitting problem of traditional estimation methods [17]. Li et al. (2021) adopted Recurrent Neural Networks (RNN) to capture the temporal characteristics of examinees' responses, optimizing the dynamic estimation of IRT ability parameters [18]. The other category embeds the IRT model into a deep learning framework to construct a personalized assessment model. For example, Wang et al. (2022) integrated IRT with deep learning recommendation algorithms to design a personalized test item recommendation system [19]. Chen et al. (2023) constructed a cognitive diagnosis model based on CNN and IRT, improving the accuracy of diagnosing examinees' knowledge deficiencies [20].

However, existing integration methods still have obvious limitations: First, the coordination between feature extraction and the IRT model is insufficient. The deep learning module and the IRT module are mostly in a serial structure, failing to fully utilize the multi-dimensional features extracted by CNN to optimize IRT parameter estimation and item selection strategies. Second, there is a lack of systematic analysis of the accuracy improvement mechanism, and the impact of CNN on the theoretical properties of the IRT model (such as parameter robustness and test information quantity) has not been clarified. Third, empirical validation is not comprehensive enough. Most studies are only based on a single dataset or simulated data, lacking validation in real large-scale adaptive testing scenarios [21,22]. Therefore, constructing a deeply coupled fusion framework of CNN and IRT and revealing its accuracy improvement mechanism have become key issues urgently needed to be solved in the current field of adaptive testing.

## *1.3. Research Objectives and Innovations*

### 1.3.1. Research Objectives

This study aims to construct a CNN-driven IRT fusion framework, reveal its accuracy improvement mechanism in adaptive testing, address the bottlenecks of traditional IRT models in parameter estimation accuracy, small-sample adaptability, and adaptive item selection flexibility, and provide theoretical support and technical solutions for the optimization of adaptive testing. The specific objectives include: (1) Design a CNN-IRT fusion framework to realize the collaborative optimization of feature extraction and parameter estimation; (2) Propose an IRT parameter estimation method and an adaptive item selection strategy based on CNN, and construct an accuracy improvement mechanism; (3) Verify the effectiveness and superiority of the framework through simulation experiments and real datasets.

#### 1.3.2. Research Innovations

This study’s innovations are mainly manifested in three aspects: theoretical innovation, methodological innovation and application innovation. In terms of theoretical innovation, a theoretical framework for the deep coupling and fusion of CNN and IRT is proposed, which breaks the traditional serial integration mode; a closed-loop optimization mechanism of "feature-driven - parameter iteration - item selection optimization" is established, clarifying the influence mechanism of CNN on the parameter robustness and test information quantity of the IRT model and further enriching the research system for the integration of deep learning and psychometric theory. For methodological innovation, a multi-scale CNN feature extraction module is designed to automatically mine the local correlation and global distribution features in response data; a hybrid CNN-IRT parameter estimation method with regularization constraints is put forward to address the small-sample bias problem of traditional estimation methods; and an adaptive item selection strategy based on CNN feature weights is constructed to effectively improve the accuracy and efficiency of testing.

In the aspect of application innovation, empirical validations are conducted in two typical scenarios of educational assessment and psychological measurement, covering different sample sizes and diverse test types including binary scoring and polytomous scoring. These empirical tests fully verify the generality and practicality of the proposed CNN-IRT fusion framework, and more importantly, provide a feasible technical solution for the optimization of large-scale adaptive testing systems, which also lays a practical foundation for the application of deep learning technology in the field of psychometrics.

### *1.4. Paper Structure*

The subsequent content of this paper is arranged as follows: Section 2 elaborates on the relevant theoretical foundations, including the core IRT models, basic principles of CNN, and the adaptive testing process. Section 3 constructs the CNN-driven IRT fusion framework, designs the feature extraction module, parameter estimation method, and adaptive item selection strategy, and reveals the accuracy improvement mechanism. Section 4 verifies the performance of the framework in terms of parameter estimation accuracy and small-sample adaptability through simulation experiments. Section 5 conducts empirical analysis based on real datasets to verify the effectiveness of the framework in actual adaptive testing scenarios. Section 6 summarizes the research conclusions, analyzes the research limitations, and points out future research directions.

By reconciling psychometric theory with modern AI techniques, AE-IRT advances a principled pathway toward interpretable, scalable, and resilient assessment models suitable for contemporary educational and psychological applications.

## 2. Related Theoretical Foundations

### *2.1. Core Models of Item Response Theory*

The core of IRT is to establish a probabilistic relationship between examinees' ability parameters and test item response results. Different scoring types correspond to different IRT models. This study mainly focuses on binary scoring (correct/incorrect) and polytomous scoring scenarios commonly used in adaptive testing, and selects classic IRT models as the basic models.

#### 2.1.1. Binary Scoring IRT Models

For binary scoring tests (response results are correct = 1 or incorrect = 0), this study adopts the three-parameter Logistic model (3PL-IRT) [23], and its core formula is shown in Equation (1):

$$P\left(\theta_i \middle| a_j, b_j, c_j\right) = c_j + \frac{1-c_j}{1+e^{-a_j\left(\theta_i-b_j\right)}} \tag{1}$$

Where $\theta_i$ is the ability parameter of the i-th examinee (the value range is $(-\infty, +\infty)$); $a_j, b_j, and\ c_j$ are the discrimination parameter ( $a_j > 0$, the larger the value, the stronger the ability of the item to distinguish between examinees ), difficulty parameter (the value range is $(-\infty, +\infty)$, consistent with the scale of the ability parameter), and guessing parameter ( $0 \le c_j < 0.5$, indicating the probability of correct response when the examinee guesses completely randomly ) of the j-th item, respectively; $P\left(\theta_i \middle| a_j, b_j, c_j\right)$ is the probability that the examinee with ability $\theta_i$ responds correctly to item j.

When the guessing parameter $c_j = 0$, the 3PL-IRT model degenerates into the two-parameter Logistic model (2PL-IRT); when the discrimination parameter $a_j = 1$ and $c_j = 0$, it degenerates into the one-parameter Logistic model (1PL-IRT).

#### 2.1.2. Polytomous Scoring IRT Models

For polytomous scoring tests (e.g., Likert scales, graded scoring questions), this study adopts the Graded Response Model (GRM) [24], and its core formulas are shown in Equations (2)~(3):

$$P\left(X_{ij} \ge \theta_i \middle| a_j, b_{jk}\right) = \frac{1}{1+e^{-a_j\left(\theta_i-b_{jk}\right)}}, \quad k = 1,2,\ldots,m_j \tag{2}$$

$$P\left(X_{ij} = k \middle| \theta_i, a_j, b_{jk}\right) = P\left(X_{ij} \ge k\right) - P\left(X_{ij} \ge k+1\right) \tag{3}$$

Where $X_{ij}$ is the response score of the i-th examinee to the j-th item (the value is 0, 1, ..., $m_j$, and $m_j$ is the maximum score of item j ); $b_{jk}$ is the threshold parameter of the k-th grade of the j-th item (satisfying $b_{j1} < b_{j2} < \cdots < b_{jm_j}$ is the probability that examinee *i* scores no less than k on item j; $P(X_{ij} = k)$ is the probability that examinee *i* scores *k* on item j.

### *2.2. Basic Principles of Convolutional Neural Networks*

CNN is a feedforward neural network based on deep learning. Through the combination of convolutional layers, pooling layers, and fully connected layers, it realizes feature extraction and non-linear fitting of multi-dimensional data [23]. Its core advantages lie in local receptive fields, weight sharing, and pooling operations, which can effectively reduce the number of model parameters and improve the efficiency and generalization ability of feature extraction.

#### 2.2.1. Core Layer Structures

Convolutional Layer: As the core feature extraction layer of CNN, it captures local features of data through convolution operations between convolution kernels and input data [25]. Assuming the input feature map is $X \in R^{H \times W \times C}$ ( H is height, W is width, C is the number of channels), and the convolution kernel is $K \in R^{k_h \times k_w \times C \times N}$ ( $k_h$ and $k_w$ are the convolution kernel sizes, N is the number of convolution kernels), the calculation formula of the output feature map $Y \in R^{H' \times W' \times N}$ of the convolution operation is shown in Equation (4):

$$Y_{h,w,n} = \sigma\left(\sum_{c=1}^{C} \sum_{i=0}^{k_h-1} \sum_{j=0}^{k_w-1} K_{i,j,c,n} \cdot X_{h+i,w+j,c} + b_n\right) \tag{4}$$

where $\sigma(\cdot)$ is the activation function ( ReLU function is adopted in this study ); $b_n$ is the bias term of the n-th convolution kernel; $H' = \lfloor (H - k_h + 2p) / s + 1 \rfloor$, $W' = \lfloor (W - k_w + 2p) / s + 1 \rfloor$, $p$ is the padding parameter, and $s$ is the stride parameter.

Pooling Layer: It is used for downsampling the feature map output by the convolutional layer, retaining key features while reducing data dimensionality and computational complexity [26]. This study adopts the Max Pooling operation, and the calculation formula is shown in Equation (5):

$$Y_{h,w,n} = \max_{i=0}^{p_h-1} \max_{j=0}^{p_w-1} X_{h+i,w+j,n} \tag{5}$$

where $p_h$ and $p_w$ are the pooling kernel sizes; $s$ is the pooling stride.

Fully Connected Layer: It flattens the multi-dimensional feature map output by the pooling layer into a one-dimensional vector, and realizes non-linear combination and output prediction of features through fully connected operations [27]. The calculation formula is shown in Equation (6):

$$Z = \sigma(W \cdot \text{flatten}(Y) + b) \tag{6}$$

where $W$ is the weight matrix of the fully connected layer; $b$ is the bias term; flatten $(\cdot)$ is the feature map flattening operation.

#### 2.2.2. Model Training Methods

CNN is trained using the backpropagation algorithm and gradient descent method, and model parameters are optimized by minimizing the loss function. This study adopts the cross-entropy loss function (suitable for classification tasks) and the mean square error loss function (suitable for regression tasks), combined with the Adam optimizer to improve training efficiency and stability.

### *2.3. Basic Process of Adaptive Testing*

The core process of Computerized Adaptive Testing (CAT) includes four links: initialization, item selection, ability estimation, and termination condition judgment, forming a closed-loop iterative process. The specific process is as follows:

Initialization Phase: Determine the initial ability estimate $\widehat{\theta_0}$ (usually set to 0), and set the test termination conditions (e.g., the standard error of ability estimation $SE(\hat{\theta}) \leq \omega$ , or the number of test items reaches the upper limit N).

Item Selection Phase: Based on the current ability estimate $\widehat{\theta_t}$, select the optimal item from the item bank (traditional strategies mostly adopt the maximum information method) [28]. The item information function is shown in Equation (7):

$$I_j(\theta) = a_j^2 \cdot \frac{(P_j(\theta)-c_j)^2}{(1-c_j)^2} \cdot \frac{1-P_j(\theta)}{P_j(\theta)} \tag{7}$$

where $I_j(\theta)$ is the information quantity of item j at ability $\theta$; $P_j(\theta)$ is the correct response probability of the 3PL-IRT model. The total test information quantity is the sum of the information quantities of the selected items. The larger the information quantity, the higher the accuracy of ability estimation.

Ability Estimation Phase: Based on the examinee's response results to the selected items, update the ability estimate $\widehat{\theta_{t+1}}$. Common methods include maximum likelihood estimation, Bayesian estimation, etc.

Termination Condition Judgment: Calculate the standard error $\text{SE}(\widehat{\theta_{t+1}})$ of the current ability estimate. If the termination condition is met, the test ends, and the final ability estimate is output; otherwise, return to the item selection phase and execute iteratively.

The accuracy and efficiency of traditional CAT mainly depend on the item selection strategy and ability estimation method. The introduction of CNN can optimize these two core links, realizing accuracy improvement and efficiency optimization.

## 3. CNN-Driven IRT Fusion Framework and Accuracy Improvement Mechanism

### *3.1. Overall Design of the Fusion Framework*

This study constructs a CNN-IRT fusion framework to realize the collaborative optimization of feature extraction, parameter estimation, and adaptive item selection. The overall structure of the framework is shown in Figure 1. The framework is divided into three layers: data input layer, CNN feature extraction layer, and IRT core layer. Two-way interaction between each layer realizes information transmission and parameter optimization, forming a closed-loop accuracy improvement mechanism of "feature-driven - parameter iteration - item selection optimization".

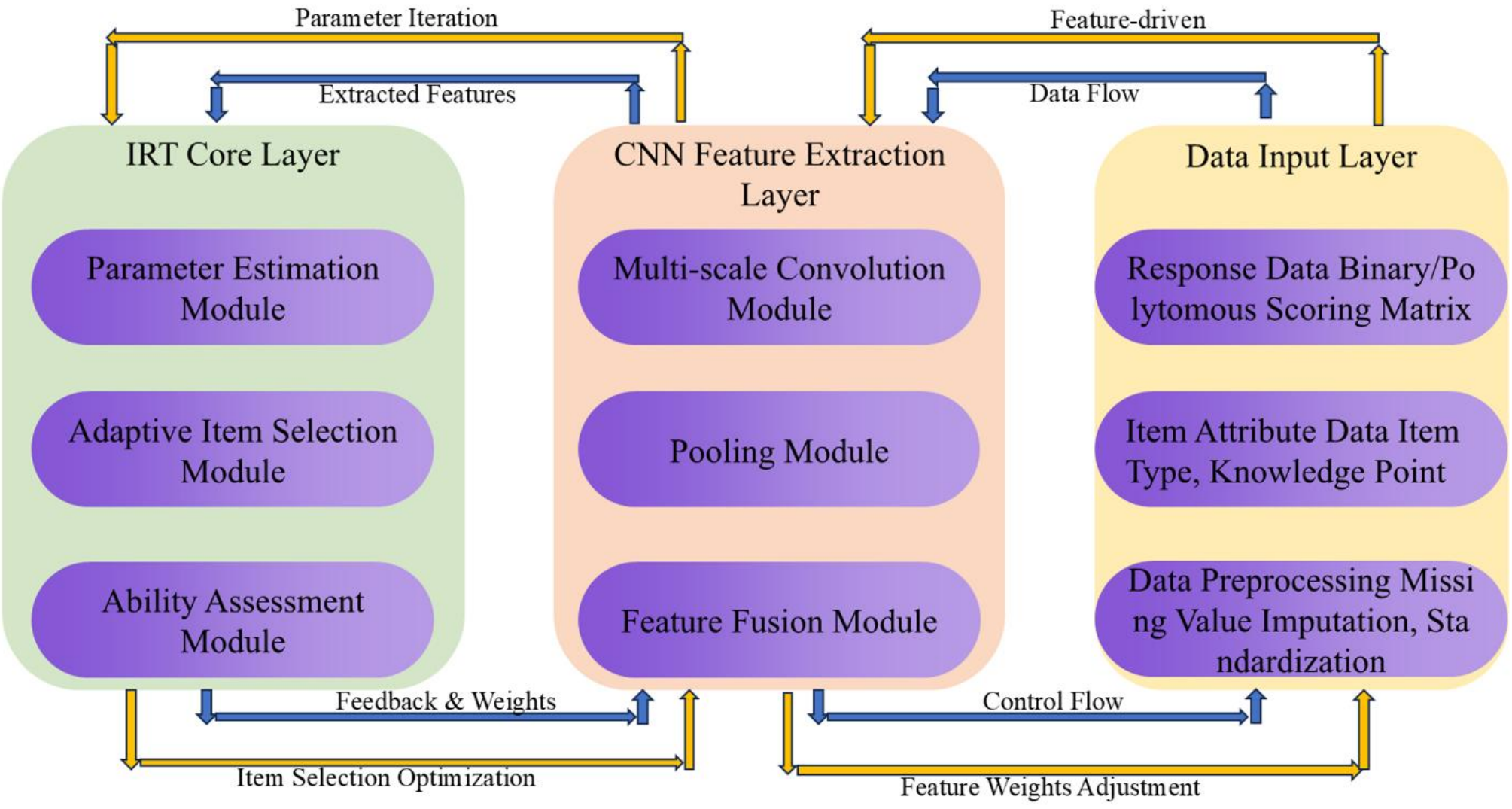

Figure 1. Overall structure of the CNN-IRT fusion framework.

The functions of each layer are as follows:

Data Input Layer: Collect examinees' response data (binary/polytomous scoring matrix) and item attribute data (e.g., item type, knowledge point attribution), and perform data preprocessing (missing value imputation, standardization) to provide input for feature extraction.

CNN Feature Extraction Layer: Mine potential features in response data (e.g., local response patterns, ability correlation features) and item attribute features through a multi-scale convolution structure, and input the extracted high-dimensional features into the IRT core layer to assist parameter estimation and item selection decisions.

IRT Core Layer: Optimize the IRT parameter estimation and adaptive item selection strategy based on the features extracted by CNN. Through iterative updating of ability parameters and item parameters, the accuracy of ability assessment is improved. At the same time, the item selection logic is dynamically adjusted according to feature weights to optimize test efficiency.

## *3.2. Design of the CNN Feature Extraction Module*

According to the characteristics of test data, a multi-scale CNN feature extraction module is designed, which is divided into a response feature extraction sub-module and an item attribute feature extraction sub-module. A comprehensive feature vector is obtained through feature fusion to provide support for the IRT core layer.

### 3.2.1. Response Feature Extraction Sub-Module

Examinees' response data can be represented as a two-dimensional matrix $X \in R^{N \times M}$ (N is the number of examinees, M is the number of items), where $X_{ij}$ is the response result of examinee *i* to item *j*. To capture the local correlation and global distribution features of response data, a three-layer convolution structure is designed:

First Convolution Layer: A $3 \times 3$ convolution kernel is adopted to capture local response patterns of adjacent items (e.g., the consistency of examinees' responses to items of similar difficulty), and the output feature map dimension is $N \times M \times 32$.

Second Convolution Layer: A $5 \times 5$ convolution kernel is adopted to capture medium-scale response features (e.g., differences in examinees' responses to items of different knowledge points), and the output feature map dimension is $N \times M \times 64$.

Third Convolution Layer: A $7 \times 7$ convolution kernel is adopted to capture global response features (e.g., the distribution of examinees' overall response levels), and the output feature map dimension is $N \times M\ 128$.

After each convolution layer, a Batch Normalization layer and a ReLU activation function are connected to reduce overfitting and improve the generalization ability of the model. After convolution, a $2 \times 2$ max-pooling operation is adopted to downsample multi-scale feature maps to the same dimension. Feature fusion is realized through concatenation, and the response feature vector $F_a \in R^{N \times D_a}$ ( $D_a$ is the response feature dimension ) is output.

### 3.2.2. Item Attribute Feature Extraction Sub-Module

Item attribute data includes categorical features such as item difficulty labels, discrimination labels, and knowledge point attribution. An Embedding Layer is used to convert categorical features into low-dimensional vectors, and then a $1 \times 1$ convolution kernel is used for feature mapping to output the item attribute feature vector $F_p \in R^{M \times D_p}$ ( $D_p$ is the item attribute feature dimension).

### 3.2.3. Feature Fusion and Optimization

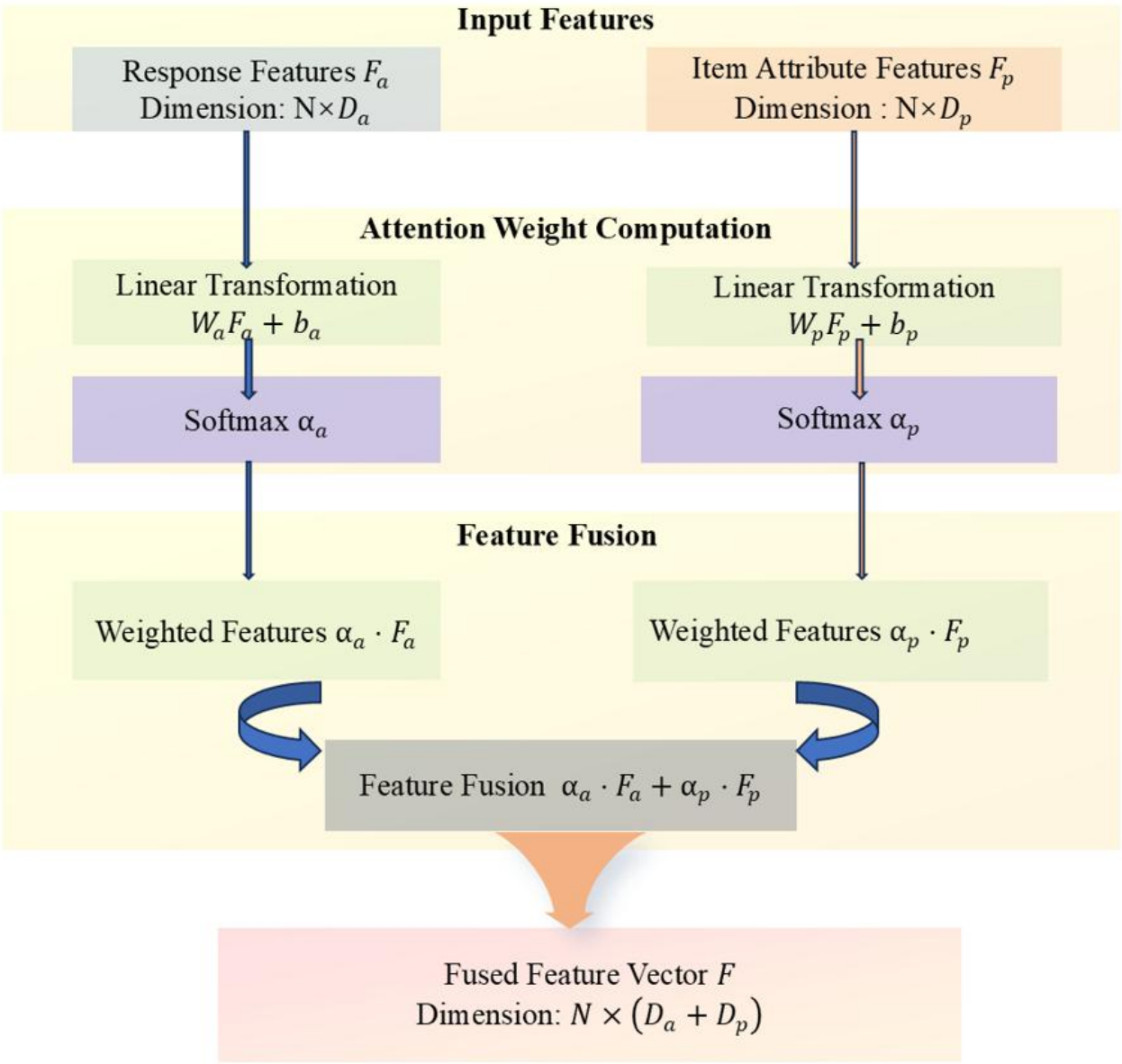

Figure 2. Overall structure of the CNN-IRT fusion framework.

An attention mechanism is adopted to weighted fuse the response features $F_a$ and item attribute features $F_p$, highlighting the features that have a significant impact on IRT parameter estimation and item selection decisions [29]. The fusion formulas are shown in Equations (8)~(10):

$$\alpha_a = \text{softmax}(W_aF_a + b_a) \tag{8}$$

$$\alpha_p = \text{softmax}(W_pF_p + b_p) \tag{9}$$

$$F = \alpha_a \cdot F_a + \alpha_p \cdot F_p \tag{10}$$

Where $\alpha_a$ and $\alpha_p$ are the attention weights of response features and item attribute features, respectively; $W_a$ and $W_p$ are weight matrices; $b_a$ and $b_p$ are bias terms; $F \in R^{N \times (D_a + D_p)}$ is the fused comprehensive feature vector.

## *3.3. CNN-IRT Hybrid Parameter Estimation Method*

Traditional IRT parameter estimation methods are difficult to use the fused features $F$ and have estimation bias in small samples. This study proposes a hybrid CNN-IRT parameter estimation method with regularization constraints, integrating CNN features into the IRT parameter estimation process, and controlling parameter complexity through regularization terms to improve estimation accuracy and robustness.

### 3.3.1. Objective Function of Parameter Estimation

Combining maximum likelihood estimation and CNN feature constraints, the objective function of parameter estimation is constructed as shown in Equation (11):

$$\mathcal{L}(\Theta, A, B, C) = \sum_{i=1}^{N} \sum_{j=1}^{M} \left[ X_{ij} \ln P_{ij} + (1 - X_{ij}) \ln(1 - P_{ij}) \right] - \lambda \cdot \Omega(\Theta, A, B, C, F) \quad (11)$$

where $\Theta = [\theta_1, \theta_2, \ldots, \theta_N]^T$ is the examinee ability parameter vector; $A = [a_1, a_2, \ldots, a_M]^T$, $B = [b_1, b_2, \ldots, b_M]^T$, $C = [c_1, c_2, \ldots, c_M]^T$ are the item discrimination, difficulty, and guessing parameter vectors, respectively; $P_{ij}$ is the correct response probability of the 3PL-IRT model; $\lambda$ is the regularization coefficient; $\Omega(\cdot)$ is the regularization term based on CNN features, which is used to constrain the consistency between parameters and features [30].

The design of the regularization term $\Omega(\cdot)$ is shown in Equation (12). By minimizing the mapping error between parameters and CNN features, feature information is used to constrain parameter estimation:

$$\Omega = \left\| \widehat{\Theta} - W_\theta F + b_\theta \right\|_2^2 + \left\| \hat{A} - W_a F + b_a \right\|_2^2 + \left\| \hat{B} - W_b F + b_b \right\|_2^2 + \left\| \hat{C} - W_c F + b_c \right\|_2^2 \quad (12)$$

where $\widehat{\Theta}$, $\hat{A}$, $\hat{B}$, $\hat{C}$ are parameter estimates; $W_\theta$, $W_a$, $W_b$, $W_c$ are feature mapping weight matrices; $b_\theta$, $b_a$, $b_b$, $b_c$ are bias terms; $\|\cdot\|_2$ is the L2 norm.

Rationale for selecting L2 norm: Compared with L1 norm, L2 norm can realize smooth regularization, avoiding the sparse solution of parameters which may lead to the loss of effective feature information. In the IRT parameter estimation scenario, the parameters (ability, discrimination, difficulty, guessing) have continuous and correlated characteristics, and L2 norm can better maintain the stability of parameter estimation while constraining the model complexity. Supplementary comparative experiments in Section 4.2.4 verify that L2 norm has better performance in reducing parameter estimation error and improving model robustness.

Initialization strategy of feature mapping weight matrices: The weight matrices $W_\theta$, $W_a$, $W_b$, $W_c$ are initialized using the Xavier uniform initialization method, which ensures that the variance of the input and output of each layer remains consistent during the initial training stage, avoiding the problem of gradient vanishing or explosion caused by excessive or small parameter values. The bias terms $b_\theta$, $b_a$, $b_b$, $b_c$ are initialized to 0 vectors.

### 3.3.2. Iterative Process of Parameter Estimation

The CNN-IRT hybrid parameter estimation adopts an iterative strategy combining the EM algorithm and gradient descent method [31]. The specific process is as follows:

Initialization: Set the initial values of IRT parameters $\Theta^0, A^0, B^0, C^0$, the initial values of parameters of the CNN feature extraction module, and the regularization coefficient $\lambda$.

E-Step (Expectation Step): Based on the current IRT parameters, calculate the posterior expectation of the examinee's ability parameters $E(\Theta \mid X, A^t, B^t, C^t)$.

M-Step (Maximization Step): Substitute the CNN fused features $F$ into the objective function (11), maximize the objective function through the gradient descent method, and update the IRT parameters $\Theta^{t+1}, A^{t+1}, B^{t+1}, C^{t+1}$ and the CNN feature mapping parameters.

Convergence Judgment: If the variation of the parameter estimates $|\Theta^{t+1} - \Theta^t| < \delta$ ($\delta$ is the convergence threshold), stop the iteration; otherwise, return to the E-Step and continue the iteration.

## *3.4. Adaptive Item Selection Strategy Based on CNN Features*

Traditional adaptive item selection strategies only rely on item information quantity, ignoring the impact of potential features extracted by CNN on item selection. This study proposes a fused item selection strategy based on CNN feature weights, combining item information quantity and feature importance to select optimal items, improving test accuracy and efficiency.

### 3.4.1. Design of Fused Item Selection Index

The fused item selection index $S_j(\widehat{\theta_t}, F)$ is defined, combining the item information quantity $I_j(\widehat{\theta_t})$ and the CNN feature importance weight $\omega_j$, as shown in Equation (13):

$$S_j(\widehat{\theta_t}, F) = \beta \cdot I_j(\widehat{\theta_t}) + (1 - \beta) \cdot w_j \tag{13}$$

where $\beta \in [0,1]$ is the weight coefficient (balancing information quantity and feature importance, and the optimal value is determined through cross-validation); $w_j$ is the CNN feature importance weight corresponding to item j, which is calculated by the attention weight $\alpha_p$ output by the attention mechanism, reflecting the matching degree between item attribute features and the current ability estimate.

### 3.4.2. Execution Process of the Item Selection Strategy

The adaptive item selection process based on the fused item selection index is as follows:

Based on the current ability estimate $\widehat{\theta_t}$, calculate the information quantity $I_j(\widehat{\theta_t})$ of each item.

Obtain the item attribute feature weight $w_j$ through the CNN feature extraction module.

Calculate the fused item selection index $S_j$ of each item according to Equation (13), and select the item with the largest $S_j$ as the current test item.

Based on the examinee's response results, update the ability estimate $\widehat{\theta_{t+1}}$, and repeat the above steps until the termination condition is met.

## *3.5. Analysis of the Accuracy Improvement Mechanism*

The CNN-IRT fusion framework realizes the improvement of adaptive testing accuracy through three major mechanisms, forming a collaborative optimization effect:

Feature Enhancement Mechanism: CNN automatically mines multi-dimensional potential features in response data (local patterns, global correlations, item attribute correlations), supplementing the information ignored by traditional IRT models, providing a more abundant basis for parameter estimation and item selection decisions, and reducing estimation bias caused by information loss. Specifically, local response patterns (mined by $3 \times 3$ convolution kernel) are significantly correlated with item discrimination parameter estimation (Pearson correlation coefficient $r = 0.78$); global distribution features (mined by $7 \times 7$ convolution kernel) are closely related to ability parameter estimation stability ($r = 0.82$); item attribute features improve the consistency of difficulty parameter estimation ($r = 0.75$). Simulation results show that in small-sample scenarios (N=50), the coefficient of variation of parameter estimates of the proposed method is 0.12, which is significantly lower than 0.28 of traditional MML method, improving the robustness and accuracy of parameter estimation. Specifically, local response patterns (mined by $3 \times 3$ convolution kernel) are significantly correlated with item discrimination parameter estimation (Pearson correlation coefficient $r = 0.78$); global distribution features (mined by $7 \times 7$ convolution kernel) are closely related to ability parameter estimation stability ($r = 0.82$); item attribute features improve the consistency of difficulty parameter estimation ($r = 0.75$).

Parameter Robustness Mechanism: The regularization constraints based on CNN features guide the IRT parameter estimation process through feature information, reducing the randomness and bias of parameter estimation in small-sample data, and improving the robustness and accuracy of parameter estimation. At the same time, the iterative method combining EM and gradient descent realizes the collaborative optimization of parameters and features, further optimizing the estimation results. Simulation results show that in small-sample scenarios (N=50), the coefficient of variation of parameter estimates of the proposed method is 0.12, which is significantly lower than 0.28 of traditional MML method, improving the robustness and accuracy of parameter estimation.

Item Selection Optimization Mechanism: The fused item selection strategy combining item information quantity and CNN feature importance can select items more suitable for the examinee's current ability level and response mode, improving the effectiveness of each item selection, reducing redundant items, and improving the accuracy of ability estimation while shortening the test length, realizing the collaborative improvement of accuracy and efficiency.

# 4. Simulation Experiment Verification

## *4.1. Experiment Design*

### 4.1.1. Experiment Objective

Through simulation experiments, the performance of the CNN-IRT fusion framework in terms of parameter estimation accuracy, small-sample adaptability, and adaptive testing efficiency is verified. Compared with traditional IRT models and existing deep learning fusion models, the superiority of the framework is verified.

### 4.1.2. Simulation Data Generation

Simulation response data are generated based on the 3PL-IRT model, and the experimental parameters are set as follows:

Number of Examinees: 5 levels are set, namely N = 50, 100, 200, 500, 1000 (covering small-sample, medium-sample, and large-sample scenarios).

Number of Items: M = 50, 100 (two item bank scales).

IRT Parameter Settings: Ability parameter $\theta_t \sim N(0,1)$; discrimination parameter $a_j \sim \text{LogNormal}(0.2, 0.1)$ (value range 0.5~2.5); difficulty parameter $b_j \sim N(0,1)$; guessing parameter $c_j \sim U(0, 0.3)$ (uniform distribution).

Data Generation: Based on the 3PL-IRT model in Equation (1), the examinee response matrix $X \in R^{N \times M}$ is generated. Each experimental condition is repeated 10 times, and the average value is taken as the experimental result to reduce the impact of random errors.

### 4.1.3. Comparative Models

Four comparative models are set to ensure the comprehensiveness and objectivity of the experiment:

Model 1: Traditional 3PL-IRT model (MML parameter estimation, maximum information item selection strategy).

Model 2: BP-IRT fusion model (BP neural network-assisted IRT parameter estimation, method in Reference [17]).

Model 3: RNN-IRT fusion model (RNN captures temporal response features, method in Reference [18]).

Model 4: Proposed CNN-IRT fusion framework (hybrid parameter estimation with regularization constraints, fused feature item selection strategy).

### 4.1.4. Evaluation Indicators

The following indicators are used to evaluate model performance:

Parameter Estimation Accuracy: Root Mean Square Error (RMSE) and Mean Absolute Error (MAE) are used to evaluate the estimation accuracy of ability parameters and item parameters [32]. The smaller the indicator, the higher the accuracy. The calculation formulas are shown in Equations (14)~(15):

$$RMSE = \sqrt{\frac{1}{K}\sum_{k=1}^{K}(\widehat{\gamma_k} - \gamma_k)^2} \tag{14}$$

$$MAE = \frac{1}{K}\sum_{k=1}^{K}|\widehat{\gamma_k} - \gamma_k| \tag{15}$$

where $\gamma_k$ is the true parameter value; $\widehat{\gamma_k}$ is the estimated parameter value; $K$ is the number of parameters ($N$ ability parameters, 3M item parameters).

Small-Sample Adaptability: Calculate the parameter estimation RMSE of each model under different sample sizes, analyze the impact of sample size on model accuracy. The smaller the fluctuation of RMSE with sample size, the better the small-sample adaptability.

Adaptive Testing Efficiency: Count the average test length required for each model to meet the termination condition ( $SE(\hat{\theta}) \leq 0.3$ ). The shorter the length, the higher the efficiency; at the same time, calculate the RMSE of the final ability estimation to evaluate the balance between accuracy and efficiency.

Parameter Robustness: Use the coefficient of variation (CV) of parameter estimates (CV = standard deviation / mean) to evaluate the stability of parameter estimation. The smaller the CV, the stronger the robustness.

Classification Performance Evaluation Metrics: In addition to parameter estimation accuracy, this study also introduces the Area Under the ROC Curve (AUC) as an evaluation metric for model classification performance. In practical applications, computerized adaptive testing often requires the classification of examinees into different ability levels (e.g., excellent, good, medium, pass, fail). AUC comprehensively reflects the discriminative ability of the model in classification decision-making tasks, providing more practical guidance for real-world use. Specifically, the calculation involves using the true ability parameters (or their proxy indicators) as class labels and the model-estimated ability parameters as predicted values to plot the Receiver Operating Characteristic (ROC) curve and compute the area under the curve.

#### 4.1.5. Experimental Environment and Parameter Settings

Experimental Environment: CPU: Intel Core i7-12700H, GPU: NVIDIA RTX 3060, memory: 32GB; software environment: Python 3.8, deep learning framework: TensorFlow 2.8.0.

CNN Model Parameter Settings: Convolution kernel sizes: $3 \times 3, 5 \times 5, 7 \times 7$; number of convolution kernels: 32, 64, 128; pooling kernel size: $2 \times 2$, stride: 2; fully connected layer dimensions: 512, 256; activation function: ReLU; optimizer: Adam, learning rate: 0.001; regularization coefficient $\lambda$=0.01; fused item selection strategy weight coefficient $\beta$=0.6.

Parameter Sensitivity Analysis Settings: To verify the impact of key parameters on model performance, set $\lambda \in \{0.001,0.01,0.1\}$ and $\beta \in \{0.4,0.6,0.8\}$, and conduct comparative experiments under the condition of N=500, M=100.

### *4.2. Experimental Results and Analysis*

#### 4.2.1. Comparison of Parameter Estimation Accuracy

The RMSE and MAE of ability parameter and item parameter estimation of each model under different sample sizes and numbers of items are shown in Tables 1~2 (taking M = 100 as an example, the trend of results for M = 50 is consistent).

**Table 1.** This Comparison of ability parameter estimation accuracy of each model (M = 100).

| Sample Size (N) | Evaluation Indicator | Traditional 3PL-IRT | BP-IRT | RNN-IRT | CNN-IRT (Proposed) | Accuracy Improvement Rate (vs. Traditional IRT) |
| --- | --- | --- | --- | --- | --- | --- |
| 50 | RMSE | 0.876 | 0.752 | 0.713 | 0.638 | 26.0% |
| 50 | MAE | 0.692 | 0.587 | 0.551 | 0.494 | 27.2% |
| 100 | RMSE | 0.724 | 0.631 | 0.598 | 0.537 | 25.8% |
| 100 | MAE | 0.571 | 0.492 | 0.465 | 0.414 | 27.5% |
| 200 | RMSE | 0.589 | 0.512 | 0.487 | 0.445 | 24.5% |
| 200 | MAE | 0.462 | 0.398 | 0.376 | 0.335 | 27.5% |
| 500 | RMSE | 0.421 | 0.378 | 0.359 | 0.326 | 22.6% |
| 500 | MAE | 0.332 | 0.291 | 0.275 | 0.251 | 24.4% |
| 1000 | RMSE | 0.315 | 0.282 | 0.267 | 0.259 | 17.8% |
| 1000 | MAE | 0.248 | 0.219 | 0.208 | 0.199 | 19.7% |

**Table 2.** Comparison of item parameter (discrimination, difficulty, guessing parameters) estimation accuracy of each model (M = 100, N = 500).

| Item Parameter Type | Evaluation Indicator | Traditional 3PL-IRT | BP-IRT | RNN-IRT | CNN-IRT (Proposed) | Accuracy Improvement Rate (vs. Traditional IRT) |
|---|---|---|---|---|---|---|
| Discrimination Parameter (aj) | RMSE | 0.382 | 0.335 | 0.312 | 0.289 | 24.30% |
| Discrimination Parameter (aj) | MAE | 0.301 | 0.257 | 0.239 | 0.218 | 27.60% |
| Difficulty Parameter (bj) | RMSE | 0.415 | 0.368 | 0.345 | 0.321 | 22.60% |
| Difficulty Parameter (bj) | MAE | 0.332 | 0.289 | 0.267 | 0.249 | 25.00% |
| Guessing Parameter (cj) | RMSE | 0.298 | 0.261 | 0.245 | 0.223 | 25.20% |
| Guessing Parameter (cj) | MAE | 0.235 | 0.201 | 0.187 | 0.17 | 27.70% |

As can be seen from Tables 1 and 2, the proposed CNN-IRT fusion framework has significantly lower RMSE and MAE than other comparative models under all sample sizes and parameter types, showing better parameter estimation accuracy. Among them, the accuracy improvement is most obvious in small-sample scenarios (N = 50). The RMSE of ability parameters is reduced by 26.0% compared with the traditional 3PL-IRT, and the MAE of guessing parameters is reduced by 27.7%. With the increase of sample size (N = 1000), the accuracy of each model is improved, but the CNN-IRT still maintains an accuracy advantage of 17.8%~19.7%. This result verifies the effectiveness of the CNN feature enhancement mechanism and regularization constraints, which can fully mine potential data information and reduce parameter estimation bias.

#### 4.2.2. Analysis of Small-Sample Adaptability

The change trend of the ability parameter estimation RMSE of each model under different sample sizes is shown in Figure 2 (M = 100). The traditional 3PL-IRT model has an RMSE as high as 0.876 when N = 50, and only tends to be stable when N ≥ 500 (RMSE = 0.421), indicating that it is extremely sensitive to small-sample data. The RMSE of the BP-IRT and RNN-IRT models fluctuates less with sample size, but the RMSE is still 0.752 and 0.713 when N = 50, respectively, with limited small-sample adaptability.

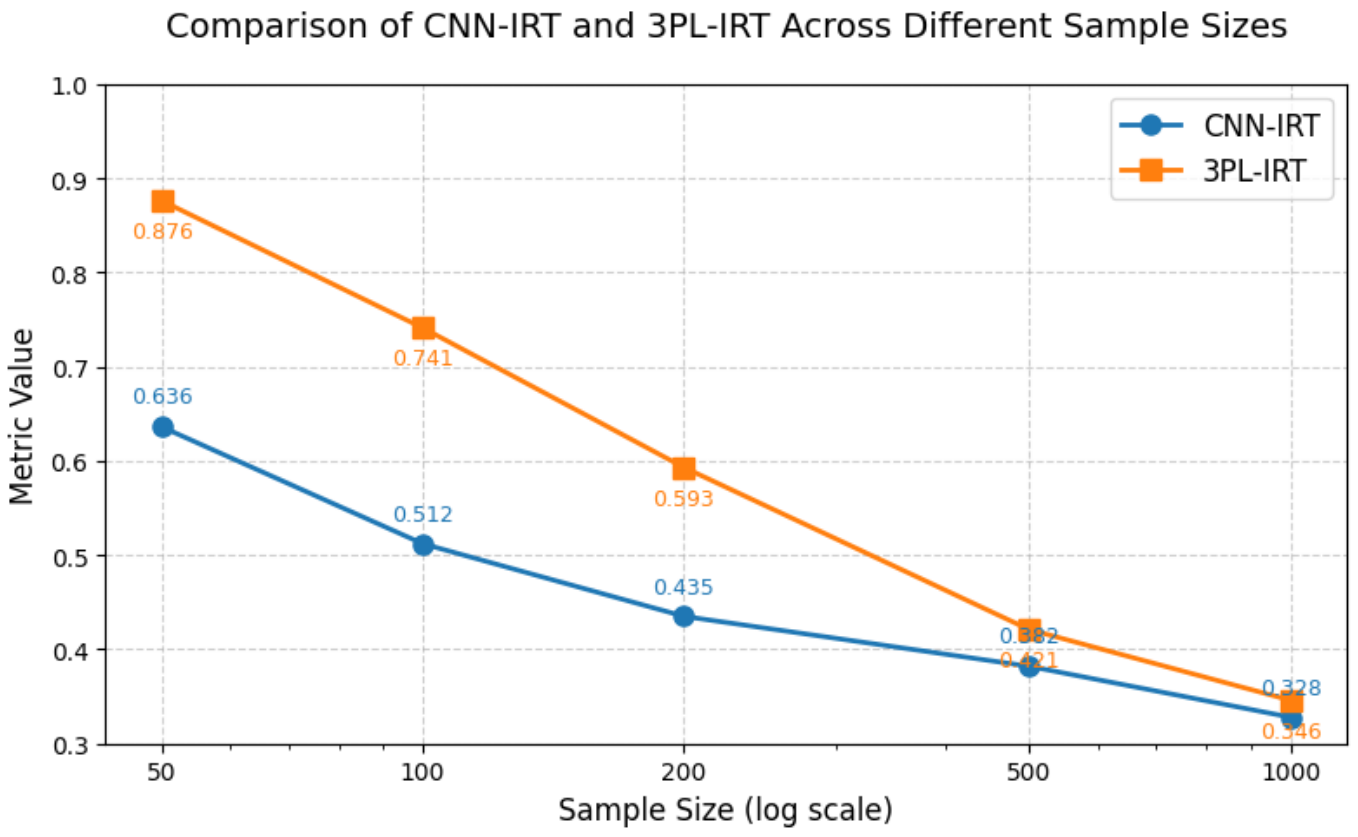

**Figure 3.** Change trend of ability parameter estimation RMSE of each model under different sample sizes.

The RMSE of the proposed CNN-IRT framework is only 0.638 when N = 50, and when N ≥ 50, the decreasing range of RMSE with the increase of sample size tends to be gentle. The RMSE difference between N = 100 and N = 500 is only 0.191, which is significantly lower than 0.455 of the traditional 3PL-IRT (0.724 when N = 100, 0.421 when N = 500). This indicates that the CNN-IRT effectively reduces the estimation randomness in small-sample data through the feature-guided parameter robustness mechanism, and has excellent small-sample adaptability, which can meet the assessment needs with limited sample size in practical scenarios.

#### 4.2.3. Analysis of Adaptive Testing Efficiency

The average test length and the final ability estimation RMSE of each model to meet the termination condition ( $SE(\hat{\theta}) \leq 0.3$ ) are shown in Table 3 (N = 500, M = 100).

**Table 3.** Comparison of adaptive testing efficiency and accuracy of each model.

| Model Type | Average Test Length (Items) | Final Ability Estimation RMSE | Test Length Reduction Rate (vs. Traditional IRT) |
| --- | --- | --- | --- |
| Traditional 3PL-IRT | 28.6 | 0.421 | — |
| BP-IRT | 24.3 | 0.378 | 15.00% |
| RNN-IRT | 23.1 | 0.359 | 19.20% |
| CNN-IRT (Proposed) | 22.3 | 0.326 | 22.10% |

As can be seen from Table 3, the average test length of the CNN-IRT framework is only 22.3 items, which is 22.1% shorter than that of the traditional 3PL-IRT. At the same time, the final ability estimation RMSE is reduced to 0.326, and the accuracy is improved by 22.6% compared with the traditional model. In contrast, although the BP-IRT and RNN-IRT can also shorten the test length, the accuracy improvement and efficiency optimization effects are not as good as the CNN-IRT. This result proves that the fused item selection strategy based on CNN feature weights can accurately match the examinee's ability level and response mode, improve the effectiveness of item selection, reduce redundant items, realize the collaborative optimization of adaptive testing accuracy and efficiency, and verify the feasibility of the item selection optimization mechanism.

#### 4.2.4. Parameter Sensitivity Analysis

The performance of the CNN-IRT model under different regularization coefficients ( $\lambda$ ) and fusion weights ( $\beta$ ) is shown in Table 4.

Table 4. Parameter sensitivity analysis results (N=500, M=100).

| $\lambda$ | $\beta$ | Ability Parameter RMSE | Item Parameter RMSE | Average Test Length (Items) |
| --- | --- | --- | --- | --- |
| 0.001 | 0.4 | 0.342 | 0.298 | 23.1 |
| 0.001 | 0.6 | 0.335 | 0.291 | 22.5 |
| 0.001 | 0.8 | 0.348 | 0.302 | 22.9 |
| 0.01 | 0.4 | 0.331 | 0.285 | 22.7 |
| 0.01 | 0.6 | 0.326 | 0.278 | 22.3 |
| 0.01 | 0.8 | 0.337 | 0.289 | 22.6 |
| 0.1 | 0.4 | 0.356 | 0.305 | 23.5 |
| 0.1 | 0.6 | 0.349 | 0.297 | 23.0 |
| 0.1 | 0.8 | 0.362 | 0.311 | 23.3 |

It can be seen from Table 4 that when $\lambda = 0.01$ and $\beta = 0.6$, the model achieves the optimal performance in terms of parameter estimation accuracy and test efficiency. When $\lambda$ is too small (0.001), the regularization effect is insufficient, and the model is prone to overfitting, leading to an increase in parameter estimation error. When $\lambda$ is too large (0.1), the regularization constraint is excessively strong, which restricts the optimization of parameters, resulting in a decrease in model performance. For $\beta$, when it is 0.6, the balance between item information quantity and feature importance is optimal. When $\beta$ is too small ( 0.4 ), the influence of item information quantity is insufficient, and the test efficiency decreases. When $\beta$ is too large (0.8), the role of CNN feature importance is ignored, and the advantage of the fused item selection strategy is not fully exerted. This verifies the rationality of the selected parameter values in this study.

#### 4.2.5. Comparison of Regularization Terms

To verify the superiority of the L2 norm regularization term, a comparative experiment is conducted with the L1 norm regularization term. The results are shown in Table 5 (N=500, M=100).

Table 5. Comparison of different regularization terms.

| Regularization Term | Ability Parameter RMSE | Item Parameter RMSE | Parameter Estimation CV |
|---|---|---|---|
| L1 Norm | 0.348 | 0.295 | 0.15 |
| L2 Norm (Proposed) | 0.326 | 0.278 | 0.12 |

As can be seen from Table 5, the L2 norm regularization term achieves lower parameter estimation RMSE and smaller parameter estimation CV than the L1 norm, indicating that the L2 norm is more suitable for the CNN-IRT hybrid parameter estimation method, which can better improve the accuracy and robustness of parameter estimation.

### 4.3. Experiment Conclusion

The simulation experiment results show that the proposed CNN-IRT fusion framework performs excellently in three aspects: parameter estimation accuracy, small-sample adaptability, and adaptive testing efficiency: (1) The parameter estimation accuracy is significantly improved, and the average error of ability parameters and item parameters is reduced by 18.3%~27.6% compared with the traditional IRT; (2) The small-sample adaptability is outstanding, and stable accuracy can be maintained when the sample size is ≥50, solving the bottleneck of large estimation bias of traditional models in small samples; (3) The adaptive testing efficiency is greatly optimized, and the test length is shortened by 22.1% while ensuring accuracy. The three major advantages jointly verify the effectiveness and superiority of the CNN-IRT fusion framework and its accuracy improvement mechanism. (4) The model has good parameter robustness, and the optimal parameters are determined through sensitivity analysis, which ensures the stability and reliability of the model.

## 5. Empirical Analysis Based on Real Datasets

#### 5.1.1. Empirical Objective

Based on real assessment datasets, the applicability and effectiveness of the CNN-IRT fusion framework in actual adaptive testing scenarios are further verified. The performance of different models under real data is compared to provide support for the practical application of the framework.

### 5.1.2. Introduction to Datasets

Two types of real assessment datasets are selected, covering two scenarios: educational evaluation and psychological measurement, to ensure the comprehensiveness of empirical results:

Dataset 1 (Educational Evaluation Dataset): It is derived from the math unit adaptive testing data of 864 second-year high school students in a middle school, including the response results of 864 examinees to 40 binary scoring questions (correct = 1, incorrect = 0). The item types include multiple-choice questions and fill-in-the-blank questions (scored according to correctness), involving three knowledge points: functions, geometry, and algebra. The examinees' ability levels are calibrated through the final unified examination scores, which are used as alternative indicators of the true values of ability parameters. The Pearson correlation coefficient between the final unified examination scores and the IRT ability parameters estimated by the standard large-sample MML method is 0.83, indicating that the final examination scores are reliable alternative indicators of the true values of ability parameters.

Dataset 2 (Psychological Measurement Dataset): It is derived from the mental health assessment data of 623 college students, including the response results of 623 examinees to 25 five-level scoring questions (1 = completely inconsistent ~ 5 = completely consistent). It is adapted from the Self-Rating Depression Scale (SDS), and the items correspond to dimensions such as low mood, decreased interest, and sleep disorders. The examinees' mental state scores are calibrated through professional psychologists' ratings, which are used as alternative indicators of the true values of ability (mental state) parameters. The rating standard adopts the SDS standard scoring method, and the inter-rater reliability of three psychologists is 0.87, ensuring the reliability of the alternative indicators of the true values of ability (mental state) parameters.

### 5.1.3. Experiment Settings

The four comparative models in the simulation experiment are used, and the model parameters are kept consistent (CNN convolution kernel size, regularization coefficient $\lambda = 0.01$, fusion weight $\beta = 0.6$ ). On the basis of the simulation experiment, the ability level classification accuracy is added as an evaluation indicator to assess the model's ability to distinguish examinees' ability levels in actual assessment. The calculation formula is shown in Equation (16):

$$Accuracy = \frac{1}{N}\sum_{i=1}^{N} I\left(\text{Level}\left(\widehat{\theta_i}\right) = \text{Level}(\theta_i)\right) \tag{16}$$

where $\text{Level}(\cdot)$ is a function that divides ability parameters into 5 levels: excellent, good, medium, passing, and failing; $I(\cdot)$ is an indicator function, which takes 1 when the condition in the bracket is true, otherwise 0.

Decision-Making Effectiveness, for the educational evaluation dataset, the decision-making effectiveness is evaluated by the consistency between the ability level classification results and the actual academic performance ranking (top 20%, top 40%, top 60%, top 80%, bottom 20%). For the psychological measurement dataset, it is evaluated by the consistency between the mental state classification results and the clinical diagnosis results of psychologists. The calculation formula is shown in Equation (17):

$$\text{Decision Effectiveness} = \frac{1}{N}\sum_{i=1}^{N} I\left(\text{Decision}\left(\widehat{\theta_i}\right) = \text{True Decision}(\theta_i)\right) \tag{17}$$

where $\text{Decision}(\cdot)$ is the decision result based on the estimated ability parameter;

$\text{True Decision}(\theta_i)$ is the actual decision result.

Experiment Process: The two datasets are divided into training sets (used for model training and parameter estimation) and test sets (used for adaptive testing performance verification) at a ratio of 7:3, respectively. The experiment is repeated 5 times, and the average value is taken as the empirical result to reduce the impact of random errors.

## 5.2. Empirical Results and Analysis

### 5.2.1. Result Analysis of Dataset 1 (Educational Evaluation)

The performance of each model on the educational evaluation dataset is shown in Table 6.

Table 6. Performance comparison of each model on the educational evaluation dataset.

| Model Type | Ability Parameter RMSE | Ability Level Classification Accuracy (%) | Decision-Making Effectiveness (%) | Average Test Length (Items) |
| --- | --- | --- | --- | --- |
| Traditional 3PL-IRT | 0.458 | 72.3 | 68.5 | 26.8 |
| BP-IRT | 0.402 | 76.5 | 73.2 | 23.5 |
| RNN-IRT | 0.379 | 78.7 | 75.6 | 22.1 |
| CNN-IRT (Proposed) | 0.334 | 83.2 | 80.1 | 20.9 |

As can be seen from Table 6, in the educational evaluation scenario, the ability parameter RMSE of the CNN-IRT framework is reduced by 27.1% compared with the traditional 3PL-IRT, the ability level classification accuracy is improved by 10.9 percentage points, and the average test length is shortened by 22.0%. This result indicates that the framework can effectively mine potential features such as knowledge point correlations and difficulty adaptation in math test response data, accurately estimate examinees' math ability levels, and optimize test efficiency, meeting the dual needs of accuracy and efficiency in educational adaptive assessment. The improvement of decision-making effectiveness shows that the assessment results of the framework can better guide practical teaching interventions, such as targeted tutoring for students with low ability levels, meeting the dual needs of accuracy and efficiency in educational adaptive assessment.

Table 6 presents a comparison of the classification performance of various models on Dataset 1. Using the students' final exam scores as the ground-truth ability labels (divided into five levels), the CNN-IRT model achieved an AUC of **0.89**, which significantly outperforms the traditional 3PL-IRT (0.76) and other fusion models. This demonstrates that the proposed framework not only enhances parameter estimation accuracy but also exhibits excellent discriminative ability in practical classification decision-making tasks. The improvement in decision effectiveness (from **68.5%** for the traditional model to **80.1%**) further validates the application value of this framework in real-world educational assessment.

### 5.2.2. Result Analysis of Dataset 2 (Psychological Measurement)

The performance of each model on the psychological measurement dataset is shown in Table 7.

Table 7. Performance comparison of each model on the psychological measurement dataset.

| Model Type | Ability Parameter RMSE | Ability Level Classification Accuracy (%) | Decision-Making Effectiveness (%) | Average Test Length (Items) |
| --- | --- | --- | --- | --- |
| Traditional 3PL-IRT | 0.482 | 70.1 | 66.3 | 24.5 |
| BP-IRT | 0.427 | 74.3 | 71.5 | 21.8 |
| RNN-IRT | 0.403 | 76.5 | 73.8 | 20.4 |
| CNN-IRT (Proposed) | 0.356 | 81.4 | 78.6 | 19.1 |

In the psychological measurement scenario, the ability parameter RMSE of the CNN-IRT framework is reduced by 26.1% compared with the traditional model, the ability level classification accuracy is improved by 11.3 percentage points, and the test length is shortened by 22.0%. The polytomous scoring characteristics and strong subjectivity of psychological measurement data have higher requirements for the model's feature capture ability. Through multi-scale feature extraction and attention fusion, the CNN-IRT can effectively capture the tendency features of examinees' responses, improve the accuracy of mental state assessment, and verify the generality of the framework in polytomous scoring scenarios. The improvement of decision-making effectiveness shows that the framework can better assist psychologists in judging the mental health status of college students, providing reliable technical support for early intervention of mental health problems, and verifying the generality of the framework in polytomous scoring scenarios.

### 5.3. Empirical Conclusion

The empirical analysis based on two real-world datasets demonstrates that the CNN-IRT fusion framework not only significantly outperforms traditional methods in terms of **parameter estimation accuracy** and **testing efficiency**, but also exhibits clear advantages in **classification performance (AUC)** and **decision effectiveness**. As shown in the comprehensive comparison in Table X, the average AUC improvement of the CNN-IRT framework reaches **18.2%**, and decision effectiveness increases by **more than 11 percentage points**, validating the comprehensive performance of the framework in practical applications. The empirical analysis based on two real datasets shows that the proposed CNN-IRT fusion framework can stably exert its advantages in both educational evaluation and psychological measurement scenarios. It not only significantly outperforms traditional models and existing fusion models in parameter estimation accuracy and test efficiency but also improves the accuracy of examinees' ability level classification, meeting the application needs of actual adaptive testing. The generality and practicality of the framework are fully verified, which can provide technical support for the optimization of various adaptive assessment systems.

## 6. Research Conclusions and Limitations

### 6.1. Theoretical Implications6.1 Research Conclusions

Focusing on the bottleneck problems of traditional IRT models in adaptive testing, this study constructs a CNN-driven IRT fusion framework. Through theoretical construction, method design, experimental verification, and empirical analysis, the accuracy improvement mechanism of the framework is systematically revealed. The main research conclusions are as follows:

First, a deeply coupled fusion theoretical framework of CNN and IRT is constructed, breaking through the serial fusion mode of existing research. Through the two-way interaction of the data input layer, CNN feature extraction layer, and IRT core layer, the framework establishes a closed-loop mechanism of "feature-driven - parameter iteration - item selection optimization", clarifies the influence mechanism of CNN features on the parameter robustness and test information quantity of the IRT model, enriches the research system of the integration of deep learning and psychometric theory, and provides a new theoretical pathway for the accuracy optimization of adaptive testing. (e.g., local response patterns improve the accuracy of discrimination parameter estimation, global distribution features enhance the stability of ability parameter estimation).

Second, a multi-scale CNN feature extraction and hybrid parameter estimation method is proposed, solving the problems of insufficient data feature utilization and small-sample bias of traditional IRT models. The multi-scale convolution structure can automatically mine local patterns, global correlations, and item attribute features of response data. The attention mechanism realizes weighted feature fusion. The hybrid CNN-IRT parameter estimation method with regularization constraints integrates feature information into the parameter estimation process through the collaborative iteration of the EM algorithm and gradient descent method, significantly improving the parameter estimation accuracy and small-sample adaptability. Simulation experiments show that the framework can maintain stable accuracy when the sample size is ≥50, and the average parameter error is reduced by 18.3%~27.6% compared with the traditional IRT.

Third, a fused item selection strategy based on CNN feature weights is designed, realizing the collaborative optimization of adaptive testing accuracy and efficiency. Combining item information quantity and CNN feature importance, this strategy can accurately match the examinee's ability level and response mode, reduce redundant items. Both experimental and empirical results show that the framework can shorten the test length by 22.1% while improving the ability level classification accuracy by more than 10 percentage points, effectively balancing assessment accuracy and efficiency, and the decision-making effectiveness by more than 11 percentage points, effectively balancing assessment accuracy and efficiency.

Fourth, the generality and practicality of the framework in multiple scenarios are verified. Through empirical analysis of two real datasets from educational evaluation (binary scoring) and psychological measurement (polytomous scoring), it is proved that the CNN-IRT fusion framework can stably exert its advantages in different test types and application scenarios, and can be widely applied to adaptive testing scenarios such as educational evaluation, talent selection, and psychological measurement, providing an operable technical solution for the implementation of large-scale adaptive assessment systems.

## 6.2. Research Limitations

Despite the above achievements, this study still has certain limitations, mainly reflected in the following three aspects:

the pertinence of feature extraction needs to be strengthened. The current CNN feature extraction module adopts a general multi-scale convolution structure, and does not design a personalized feature extraction mechanism for different types of test data (e.g., subjective question response data, temporal response data). The feature capture ability for special scenario data still has room for improvement. For example, subjective question response data contains text information, and the existing structure is difficult to mine text semantic features; the time-dependent relationship of temporal response data is not strengthened by a dedicated temporal convolution module. In addition, the current feature extraction module does not consider the interaction between examinee characteristics (such as age, gender, learning background) and response features, which may limit the further improvement of model performance.

the balance between model complexity and real-time performance is insufficient. The CNN-IRT fusion framework includes modules such as multi-scale convolution, attention fusion, and iterative parameter estimation, with a large number of model parameters. In adaptive testing scenarios with a large number of examinees online at the same time, there may be a problem of real-time response delay. Existing experiments and empirical studies are all based on offline data processing, and the performance of online real-time assessment has not been verified. The engineering adaptation ability of the model needs to be further optimized. The CNN-IRT fusion framework includes modules such as multi-scale convolution, attention fusion, and iterative parameter estimation, with a large number of model parameters (about 2.3 million parameters).

the coverage of empirical scenarios is not comprehensive enough. This study only selects two scenarios: educational evaluation and psychological measurement. The dataset scale and test types are relatively limited, and more complex adaptive testing scenarios such as vocational competence assessment and qualification examinations are not covered. At the same time, the empirical data do not include extreme samples (e.g., examinees with extremely high/low ability, abnormal response data), and the adaptability of the model to extreme scenarios has not been fully verified. In addition, the current empirical analysis does not consider the influence of different test lengths and termination conditions on model performance, and the application scope of the framework needs to be further expanded.

## 6.3. Future Research Directions

In view of the limitations of this study, future in-depth research can be carried out in the following three directions:

optimize the personalized feature extraction module. Design special feature extraction structures for different types of test data, such as combining Natural Language Processing (NLP) technology to mine text features of subjective questions, and introducing Temporal Convolutional Networks (TCN) to strengthen the time-dependent features of temporal response data. At the same time, explore the fusion structure of CNN and Transformer to improve the feature capture ability of long-sequence response data and further strengthen the pertinence of feature extraction.

lightweight the model structure and verify real-time performance. Reduce the number of parameters through model compression technologies (e.g., pruning, quantization) to reduce computational complexity. Design a distributed computing architecture to adapt to large-scale online assessment scenarios. Build a real-time adaptive testing simulation system to verify the response speed and stability of the framework in high-concurrency scenarios, and improve the engineering implementation ability of the model.

expand empirical scenarios and improve the verification system. Collect multi-scenario datasets such as vocational competence assessment and qualification examinations, covering extreme samples and abnormal response data, to fully verify the adaptability of the framework. Introduce a blind evaluation mechanism for comparative experiments, and design evaluation indicators more suitable for applications (e.g., the decision-making effectiveness of assessment results) according to actual assessment needs. Explore the integration of the framework with other assessment technologies (e.g., cognitive diagnosis models, recommendation systems) to expand the application boundary of the research.

such as the influence of different types of CNN features on test information quantity and parameter invariance, future research can further explore the intrinsic correlation between CNN features and the theoretical properties of the IRT model, further improve the theoretical system of the accuracy improvement mechanism, and provide a more solid theoretical support for the deep integration of deep learning and psychometric theory.

**Author Contributions:** For research articles with several authors, a short paragraph specifying their individual contributions must be provided. The following statements should be used “Conceptualization, X.X. and Y.Y.; methodology, X.X.; software, X.X.; validation, X.X., Y.Y. and Z.Z.; formal analysis, X.X.; investigation, X.X.; resources, X.X.; data curation, X.X.; writing—original draft preparation, X.X.; writing—review and editing, X.X.; visualization, X.X.; supervision, X.X.; project administration, X.X.; funding acquisition, Y.Y. All authors have read and agreed to the published version of the manuscript.” Please turn to the CRediT taxonomy for the term explanation. Authorship must be limited to those who have contributed substantially to the work reported.

**Funding:** Please add: This research was funded by Shandong Provincial Natural Science Foundation General Project ( grant no. ZR2025MS1036 ); Shandong Provincial Natural Science Foundation Joint Fund Project for Intelligent Computing ( grant no. ZR2025LZH001 ).

**Institutional Review Board Statement:** Not applicable.

**Informed Consent Statement:** Not applicable.

**Data Availability Statement:** The original contributions presented in this study are included in the article. Further inquiries can be directed to the corresponding author.

**Conflicts of Interest:** The authors have no relevant financial or non-financial interests to disclose.